\documentclass[10pt,twocolumn,letterpaper]{article}
\usepackage[letterpaper,textwidth=6.875in,textheight=8.875in,centering,top=0.9in,footskip=0.35in]{geometry}
\usepackage{newtxtext,newtxmath}
\usepackage[dvipsnames]{xcolor}
\usepackage{graphicx,amsmath,booktabs,multirow,makecell}
\usepackage[format=plain,labelformat=simple,labelsep=period,font=small]{caption}
\usepackage[font=footnotesize,skip=3pt,subrefformat=parens]{subcaption}
\usepackage[numbers,sort&compress]{natbib}
\usepackage[hyphens]{url}
\usepackage{enumitem}
\setlist[itemize]{noitemsep,leftmargin=*,topsep=2pt}
\usepackage{titlesec}
\titleformat{\section}{\large\bfseries}{\thesection.}{0.5em}{}
\titleformat{\subsection}{\normalsize\bfseries}{\thesubsection.}{0.5em}{}
\titleformat{\subsubsection}{\normalsize\bfseries}{\thesubsubsection.}{0.5em}{}
\titlespacing*{\section}{0pt}{10pt plus 2pt minus 2pt}{5pt}
\titlespacing*{\subsection}{0pt}{8pt plus 2pt minus 2pt}{4pt}
\titlespacing*{\subsubsection}{0pt}{6pt plus 2pt minus 2pt}{3pt}
\usepackage{microtype}

\usepackage[hidelinks,breaklinks]{hyperref}
\hypersetup{pdftitle={SAVER: Leveraging Successful Demonstrations for Anomaly Diagnosis and Factor-Guided VLA Execution Recovery}}
\usepackage[capitalize]{cleveref}

\renewenvironment{abstract}{
    \begin{center}
        \large\bfseries Abstract
    \end{center}
    \par
    \noindent
    \normalsize\bfseries
    \ignorespaces
}{
    \par\vspace{0.5em}
}

\title{\textbf{SAVER: Leveraging Successful Demonstrations for Anomaly Diagnosis and Factor-Guided VLA Execution Recovery}}
\author{Boxiang Wang,
    Huizhi Chen,
    Zhiquan Wang,
    Zhaolin Yuan,
    Chao Yao \\[2pt]
    University of Science and Technology Beijing}
\date{}

\begin{document}
\maketitle
\begin{abstract}
Recent advances in vision-language-action (VLA) models have demonstrated strong generalization in robotic manipulation, yet long-horizon execution remains vulnerable to perception and control disturbances. Existing monitors detect anomalies but lack physical attribution, while rollback recovery can discard valid progress. Moreover, failure annotations remain costly despite the availability of successful demonstrations. To address these challenges, we propose a runtime diagnosis-to-recovery framework, that leverages successful executions as both priors for learning execution consistency and references for corrective recovery. We construct pseudo-inconsistent samples from successful trajectories to learn joint execution consistency, while independently modeling factor-wise marginal deviations. At runtime, joint consistency scoring detects execution anomalies, while calibrated marginal evidence identifies the affected physical factors. The resulting diagnosis guides recovery target selection from successful execution experience, enabling targeted local corrections while preserving valid task progress. Extensive experiments on LIBERO-10, SimplerEnv, and real-world manipulation tasks demonstrate that SAVER achieves 92.70\% ROC-AUC on LIBERO-10, outperforming the strongest reported baseline by 12.50 percentage points, and 84.13\% factor-level attribution accuracy, while improving end-to-end task success from 85.46\% to 92.24\% without retraining the underlying VLA policy.
\end{abstract}
\section{Introduction}
\label{sec:intro}

\begin{figure}[t]
  \centering
   \includegraphics[width=1.0\linewidth]{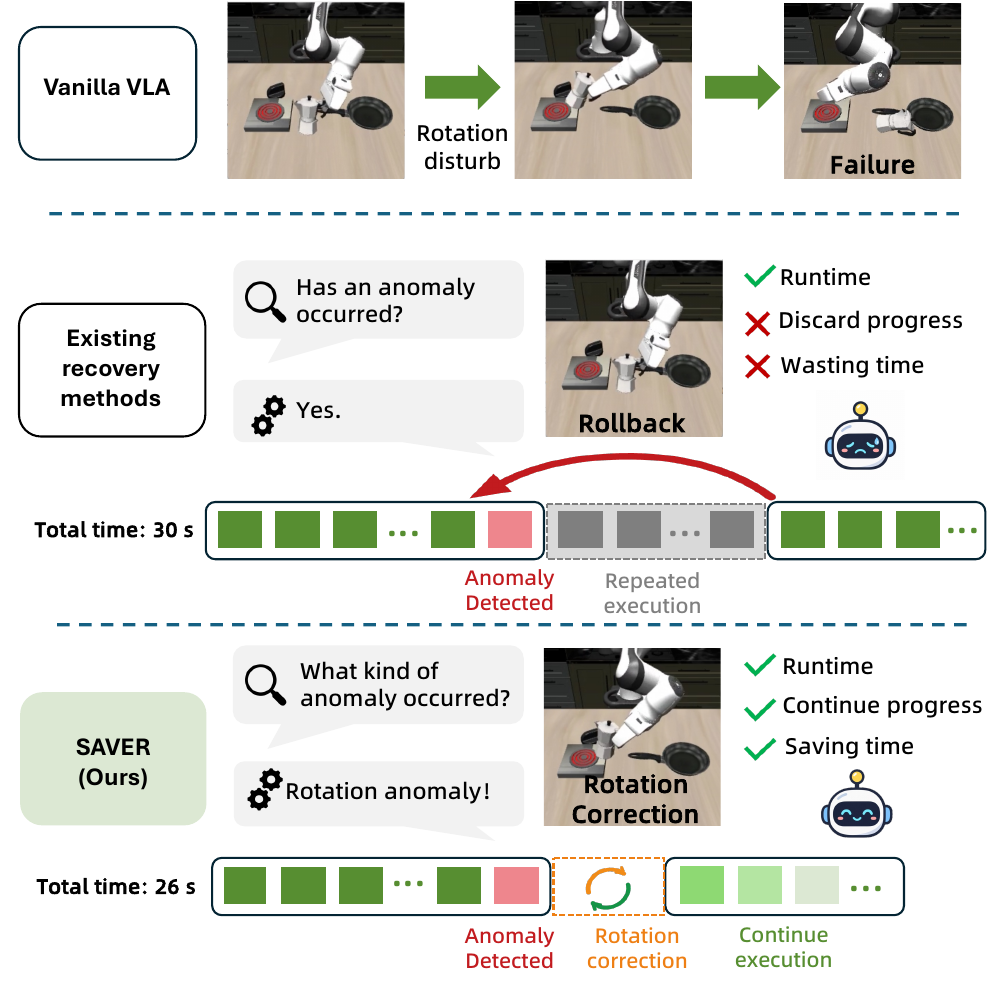}

   \caption{\textbf{Comparison between existing recovery methods and our runtime diagnosis-to-recovery framework SAVER.} After an execution anomaly occurs, rollback returns the robot to an earlier state, discarding valid task progress. Ours instead identifies the affected physical factor, performs a rotation local correction and resumes VLA execution without unnecessary trajectory repetition.}
   \label{fig:banner}
\end{figure}

Vision-Language-Action (VLA) models \cite{brohan2023rt,zitkovich2023rt,octo_2023,kimopenvla_2024} are emerging as a powerful paradigm for multi-task robotic manipulation. For embodied intelligence to move beyond laboratory demonstrations and operate reliably in household and industrial environments, robots must repeatedly execute long-horizon manipulation tasks over extended periods with minimal human supervision. However, current VLA models remain vulnerable to execution anomalies caused by perception errors, control disturbances, object displacement, and imperfect physical interactions, which can progressively drive the robot away from successful task execution \cite{liu2024model,xu2025can,gu2026safe}. Therefore, reliable robotic manipulation requires runtime monitor of execution deviations and autonomous recovery before they lead to task failure.

VLM-based approaches \cite{duan2025aha,rolland2026failure} can reason about failure causes and propose recovery plans, but their substantial inference overhead makes them unsuitable for continuous, low-latency execution monitoring. In contrast, existing lightweight detectors \cite{xu2025can,gu2026safe}, as illustrated in Figure \ref{fig:banner}, enable efficient runtime anomaly detection but typically provide only scalar anomaly scores without identifying the underlying physical deviations. Without fine-grained diagnosis, recovery often relies on coarse rollback strategies, which repeat previously completed actions and discard valid task progress. For instance, trajectory, orientation, and gripper anomalies require different corrections, yet factor-agnostic recovery treats them uniformly, introducing unnecessary execution overhead. Furthermore, existing robotic demonstration datasets predominantly contain successful executions, while collecting and annotating diverse failure trajectories is costly and time-consuming. These limitations raise a key question: \emph{Can robots leverage only successful execution data to continuously detect and attribute physical anomalies, and perform targeted recovery while preserving valid task progress?}

Our key insight is that \textbf{successful executions provide not only consistency constraints for identifying physical deviations but also valid state references for guiding recovery.} Building on this insight, we propose a runtime diagnosis-to-recovery framework that learns exclusively from successful executions and translates anomaly signals into targeted physical corrections, rather than defaulting to coarse rollback. First, we construct pseudo-inconsistent samples by mismatching visual observations, robot states, and task progress from successful executions, enabling consistency learning without requiring failure data. Second, we introduce a joint consistency and factor diagnosis module that learns cross-modal execution consistency for anomaly detection, while independently modeling the marginal distributions of trajectory, orientation, and gripper states to provide calibrated factor-wise anomaly evidence. Finally, a factor-conditioned recovery targeting module predicts suitable recovery targets based on the current execution context, diagnosed factors, and successful execution references. A trajectory planner then guides the robot toward the predicted target before returning control to the original VLA policy. Rather than treating anomaly monitoring and recovery as independent components, SAVER establishes a unified pipeline in which successful demonstrations provide both execution consistency priors and valid references for corrective actions.

In summary, our key contributions are as follows:

\begin{itemize}
\item We formulate VLA runtime reliability as a \emph{diagnosis-to-recovery} problem, and propose a factor-guided framework that leverages successful execution experience to detect and attribute execution anomalies, enabling targeted physical corrections rather than coarse rollback.

\item We propose a joint–marginal execution modeling scheme that leverages successful trajectories to learn cross-modal consistency through pseudo-inconsistency discrimination, enabling the system to determine both \emph{whether} an execution is abnormal and \emph{which} physical factors have deviated.

\item We develop a factor-guided local recovery mechanism that reuses stage-consistent successful states to correct only the affected components and preserve valid task progress under a minimal-intervention principle.

\end{itemize}

\section{Related Work}
\label{sec:related_work}

\subsection{Robot Manipulation Policies}
Robot manipulation policies have evolved from task-specific imitation learning to generalist models that generate coherent actions across tasks and embodiments. ACT, Diffusion Policy, and flow-based methods model action sequences or continuous action distributions \cite{zhao2023learning,chi2023diffusion,yan2025maniflow}, while RT-1, RT-2, PaLM-E, and VIMA integrate vision, language, and control for task-conditioned manipulation \cite{brohan2023rt,zitkovich2023rt,driess2023palm,jiang2023vima}. Open X-Embodiment, RoboCat, OpenVLA, and $\pi_0$ further improve cross-task and cross-embodiment generalization through large-scale data and pretrained models \cite{o2024open,bousmalis2023robocat,kimopenvla_2024,black2024pi_0}. Despite their strong action-generation and generalization capabilities, these policies generally lack explicit runtime anomaly detection and self-recovery, making them vulnerable to perturbations and out-of-distribution states.

\subsection{Monitoring Methods in Robot Manipulation}
Existing runtime monitoring methods aim to identify abnormal execution behaviors or predict task failures, providing early warnings for robotic manipulation. These methods broadly rely on predictive monitoring, success-only anomaly detection, or semantic reasoning. Predictive and confidence-based approaches model future dynamics, action consistency, task progress, or decision reliability to identify high-risk states \cite{liu2024model,agia2024unpacking,he2024rediffuser}. Success-only methods avoid costly failure collection by modeling normal execution distributions, including sequential anomaly calibration, shared VLA representations, and conditional normalizing flows \cite{xu2025can,gu2026safe,zhou2026rc}. VLM-based methods further provide semantic failure interpretation \cite{duan2025aha,rolland2026failure}, but often incur additional reasoning cost and offer limited direct guidance for low-level correction. In contrast, our method combines joint consistency detection with lightweight factor-level evidence for targeted physical recovery.

\subsection{Recovery Methods for Robotic Manipulation}
Existing recovery methods mainly follow three paradigms. Rollback- or rewind-based approaches restore previously validated states after failure detection \cite{zheng2026rewindilonlinefailuredetection,zhou2026rc}, but may repeat completed motions. Semantic recovery methods use language models, vision-language models, behavior trees, or neuro-symbolic planners to interpret failures and revise high-level plans \cite{huang2023inner,skreta2024replanroboticreplanningperception,guo2024doremi,liu2023reflect,schlesinger2024creating,ahmad2025unified,namasivayam2024learning}, while more recent systems learn executable correction from trajectory reasoning, synthetic recovery data, or interaction feedback \cite{tcot2026,lin2025failsafe,xiong2025autonomous,zhao2026flare}.
Our work instead focuses on continuous runtime physical diagnosis and factor-guided local recovery. We identify trajectory, orientation, and gripper deviations, and condition a stage-aware recovery target on the diagnosed factor before executing it with a trajectory planner, enabling targeted correction while preserving valid task progress. 

\section{Method}
\label{sec:method}

\begin{figure*}[t]
\centering
\includegraphics[
    width=\textwidth,
    ]
    {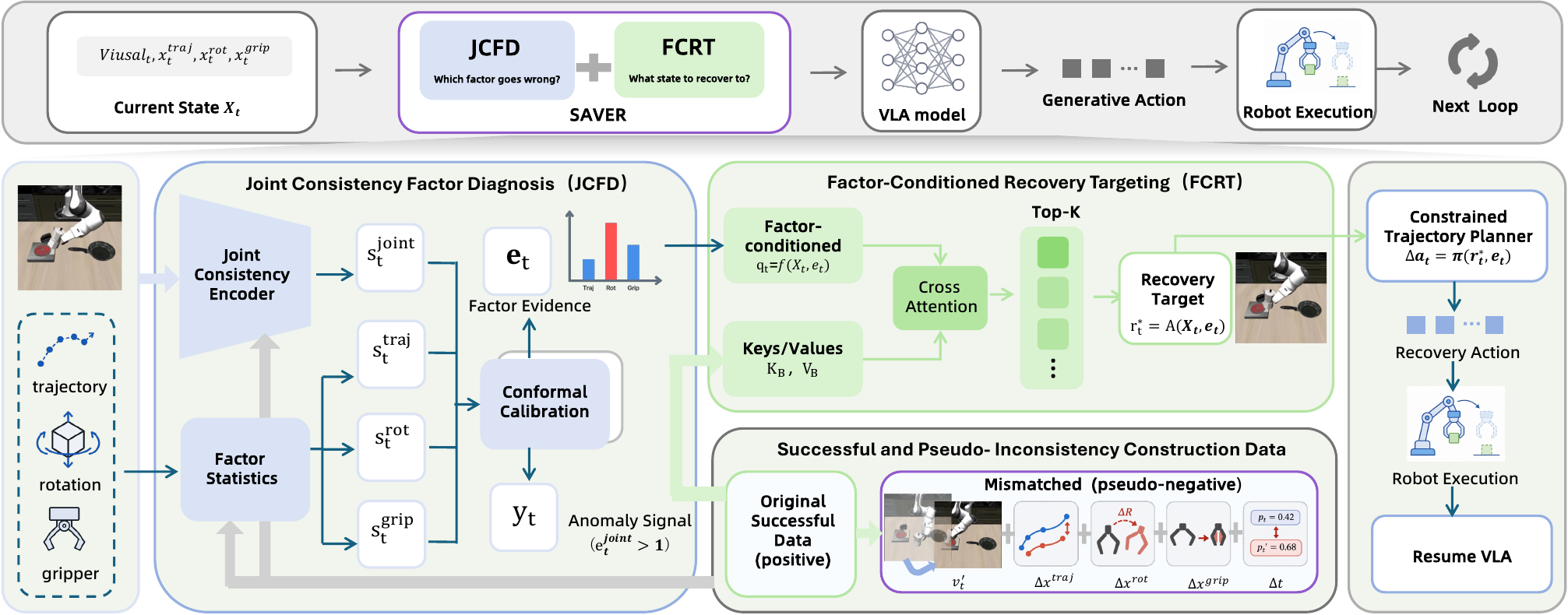}
\caption{\textbf{Overview of our runtime diagnosis-to-recovery framework SAVER.} Observations and robot states are jointly encoded for threshold-based anomaly detection, while factor-wise evidence identifies the dominant abnormal component and predict a factor-conditioned target to recover. After recovery, the VLA policy resumes control from the corrected state.}
\label{fig2}
\end{figure*}

\subsection{Problem Formulation and Framework Overview}

Given a pretrained vision-language-action policy $\pi_{\mathrm{VLA}}$, we aim to detect and recover from runtime execution anomalies without modifying the underlying policy. At control step $t$, we represent the execution state as
\begin{equation}
\mathbf X_t =
\left(
\mathbf v_t,
\mathbf x_t^{\mathrm{traj}},
\mathbf x_t^{\mathrm{rot}},
\mathbf x_t^{\mathrm{grip}},
\rho_t
\right),
\end{equation}
where $\mathbf v_t$ denotes the visual representation, $\mathbf x_t^{\mathrm{traj}}$ contains the end-effector position and local motion state, $\mathbf x_t^{\mathrm{rot}}$ represents orientation, $\mathbf x_t^{\mathrm{grip}}$ denotes the gripper state, and $\rho_t$ is a causal estimate of execution progress.
For time-based progress conditioning, we use $\rho_t=\min(n_t/T_{\mathrm{ref}},1)$, where $n_t$ counts executed policy steps and $T_{\mathrm{ref}}$ is a reference duration estimated from successful training trajectories. This provides a coarse execution-phase proxy without requiring knowledge of the eventual rollout length.

Our framework follows three stages. First, we construct pseudo-inconsistent samples from successful executions to learn valid relationships among visual observations, physical states, and task progress. Second, Joint Consistency and Factor Diagnosis (JCFD) models both cross-modal consistency and factor-wise physical deviations, producing an anomaly indicator
$y_t$ and calibrated factor evidence:

\begin{equation}
(y_t,\mathbf e_t)
=
\mathcal D_{\theta}(\mathbf X_t),
\quad
\mathbf e_t =
[e_t^{\mathrm{traj}},
e_t^{\mathrm{rot}},
e_t^{\mathrm{grip}}].
\end{equation}

Finally, when an anomaly is detected, Factor-Conditioned Recovery Targeting (FCRT) queries a successful execution memory $\mathcal B$ to predict a recovery target conditioned on the current execution and diagnosed physical deviations:
\begin{equation}
\hat{\mathbf r}_t =
\mathcal R_{\psi}
(\mathbf X_t,\mathbf e_t,\mathcal B).
\end{equation}
A constraint-aware recovery controller then generates corrective actions to approach the predicted target before returning control to the original VLA policy.

\subsection{Success-Only Pseudo-Inconsistency Construction}

To learn execution consistency without collecting
failure trajectories, we construct pseudo-inconsistent
samples from successful rollouts. Synchronized
visual observations, physical states, and progress
form positive samples $\mathbf X_t^+=\mathbf X_t$.
Negative samples are generated by replacing selected
components with those from other successful
time steps or episodes:
\begin{equation}
\mathbf X_t^- =
\operatorname{Swap}_{\mathcal S}
(\mathbf X_t^+,\mathbf X_{t'}^+),
\end{equation}
where $\mathcal S$ specifies the replaced
components, including visual observations,
physical factors, or execution progress.
Although each component originates from
successful executions, their assembled
configuration may violate normal cross-modal
relationships.

To prevent learning trivial temporal shortcuts,
we additionally construct hard mismatches using
states with nearby progress
$|\rho_t-\rho_{t'}|<\epsilon_\rho$.
The resulting synchronized and pseudo-inconsistent
pairs provide binary supervision for consistency
learning without requiring observed failures
or anomaly-type annotations.

The same successful execution data are subsequently
used to characterize nominal joint and marginal
state distributions and to construct recovery
references.

\subsection{Joint Consistency and Factor Diagnosis}

JCFD characterizes successful executions through two complementary representations: a joint representation capturing cross-modal consistency, and factor-wise marginal distributions modeling physical state regularities.

\noindent\textbf{Joint consistency learning.}
We extract visual tokens using the pretrained
SigLIP encoder of $\pi_0$. To accommodate
differences in feature dimensionality and scale,
visual observations, physical states, and progress
are independently projected into compact
representations before fusion:
\begin{equation}
\mathbf z_t^{J} =
F_{\theta}
\left(
\left[
\mathbf h_t^{\mathrm{vis}};
\mathbf h_t^{\mathrm{traj}};
\mathbf h_t^{\mathrm{rot}};
\mathbf h_t^{\mathrm{grip}};
\mathbf h_t^{\mathrm{prog}}
\right]
\right),
\end{equation}
where $\mathbf h_t^k=P_k(\mathbf x_t^k)$ denotes
the projected representation of each input
channel, with the visual and progress channels
defined analogously.

The joint encoder is trained using
\begin{equation}
\mathcal L_{\mathrm{joint}}
=
\mathcal L_{\mathrm{BCE}}
+
\lambda_{\mathrm{rec}}\mathcal L_{\mathrm{rec}}
+
\lambda_{\mathrm{temp}}\mathcal L_{\mathrm{temp}},
\end{equation}
where $\mathcal L_{\mathrm{BCE}}$ discriminates
synchronized and pseudo-inconsistent samples,
$\mathcal L_{\mathrm{rec}}$ preserves information
about synchronized multimodal inputs, and
$\mathcal L_{\mathrm{temp}}$ encourages local
temporal continuity within stable execution
segments.

After training, the auxiliary discrimination
and reconstruction heads are discarded.
The joint encoder is frozen, and embeddings
from successful trajectories are used to fit
progress-conditioned Gaussian statistics.
The joint anomaly score is computed as
\begin{equation}
s_t^J =
\sqrt{
(\mathbf z_t^J-\boldsymbol\mu_{b(t)})^\top
(\boldsymbol\Sigma_{b(t)}+\varepsilon\mathbf I)^{-1}
(\mathbf z_t^J-\boldsymbol\mu_{b(t)})
},
\end{equation}
where $b(t)$ indexes the progress interval
containing $\rho_t$. The joint score measures
deviations from successful multimodal
configurations at the corresponding progress.

\noindent\textbf{Factor-wise marginal modeling.}
Unlike the joint branch, the factor-wise branches
directly model low-dimensional physical states.
For each factor
$k\in\mathcal F=
\{\mathrm{traj},\mathrm{rot},\mathrm{grip}\}$,
we fit a progress-conditioned Mahalanobis
model using normalized successful states:
\begin{equation}
s_t^k =
\sqrt{
(\mathbf x_t^k-\boldsymbol\mu_{b(t)}^k)^\top
(\boldsymbol\Sigma_{b(t)}^k+\varepsilon\mathbf I)^{-1}
(\mathbf x_t^k-\boldsymbol\mu_{b(t)}^k)
}.
\end{equation}
These marginal scores measure deviations in
individual physical components independently
of the joint representation.

\noindent\textbf{Calibrated detection and diagnosis.}
Following the functional conformal prediction framework used in SAFE \cite{gu2026safe}, we construct a one-sided, time-varying prediction band for each detector branch using held-out successful rollouts.The joint and marginal scores capture complementary forms of execution abnormality. To account for progress-dependent score variations, we apply functional conformal calibration using held-out successful trajectories.

For each branch
$k\in\mathcal K=\{J\}\cup\mathcal F$,
we construct a time-varying upper boundary
\begin{equation}
\delta_t^k = \mu_t^k+h_t^k,
\end{equation}
where $\mu_t^k$ is the nominal score profile
and $h_t^k$ is the calibrated bandwidth.

We define normalized anomaly evidence as
\begin{equation}
e_t^k =
\frac{s_t^k}{\delta_t^k+\varepsilon},
\end{equation}
such that $e_t^k>1$ indicates that branch $k$
exceeds its calibrated boundary.

The overall anomaly indicator and activated
physical factor set are
\begin{equation}
y_t =
e_t^J>1,
\end{equation}
\begin{equation}
\mathcal A_t =
\left\{
k\in\mathcal F \mid e_t^k>1
\right\}.
\end{equation}
The joint branch detects overall execution
inconsistency, while the calibrated marginal
evidence identifies physical components
requiring attention. These values represent
statistical deviations rather than causal
failure probabilities.

\subsection{Factor-Conditioned Recovery Targeting}
Once an anomaly is detected, the original
VLA policy is temporarily suspended.
Rather than assigning a fixed correction to
each anomaly type, FCRT predicts a recovery
target by querying successful execution
experience conditioned on factor-wise evidence.

\noindent\textbf{Factor-Conditioned Reference Retrieval.}
We construct a successful execution memory
$\mathcal B=\{(\mathbf u_i,\mathbf r_i,\rho_i)\}_{i=1}^{N}$,
where $\mathbf u_i$ denotes the encoded execution
context, $\mathbf r_i$ contains the end-effector
position, orientation, and gripper state, and
$\rho_i$ denotes execution progress.
Candidate references are restricted to the same
task and a local progress neighborhood, with
incompatible task-stage references excluded
when identifiable.

To retrieve relevant references, we construct
a factor-conditioned query
\begin{equation}
\mathbf q_t =
W_Q\phi_q(\widetilde{\mathbf X}_t,\mathbf e_t),
\end{equation}
where $\widetilde{\mathbf X}_t$ masks or
down-weights unreliable physical factors
according to the diagnostic evidence.
Each reference is projected into a key-value
pair $\mathbf k_i=W_K\phi_B(\mathbf u_i,\rho_i)$
and $\mathbf v_i=W_V\phi_B(\mathbf u_i,\mathbf r_i)$.
The attention weights are computed as
\begin{equation}
\begin{aligned}
\alpha_{ti} =
\operatorname{Softmax}_{i\in\mathcal I_t}
\Big(
&\frac{\mathbf q_t^\top\mathbf k_i}{\sqrt d}
&-\lambda_d D_{\mathrm{rel}}
(\mathbf X_t,\mathbf r_i,\mathcal A_t)
\Big),
\end{aligned}
\end{equation}
where $\mathcal I_t$ denotes admissible references,
and $D_{\mathrm{rel}}$ penalizes disagreement
over physical factors considered reliable by JCFD.
This encourages retrieval of successful states
compatible with unaffected physical components.

\noindent\textbf{Continuation-Compatible Recovery Target Prediction.}
Since attention-based relevance does not
necessarily guarantee recoverability, we
first retain the top-$K$ references and
filter them according to task-continuation
compatibility:
\begin{equation}
\begin{aligned}
\mathcal K_t &=
\operatorname{TopK}_{i\in\mathcal I_t}
(\alpha_{ti}),\\
\mathcal F_t &=
\{i\in\mathcal K_t
\mid C_{\mathrm{cont}}(i,t)=1\},
\end{aligned}
\end{equation}
where $C_{\mathrm{cont}}$ evaluates compatibility
with task-stage requirements and observable
interaction conditions, considering reliable
physical factors and available task information.

The attention weights over the retained
references are renormalized as
$\bar{\alpha}_{ti}=
\alpha_{ti}/\sum_{j\in\mathcal F_t}\alpha_{tj}$.
The resulting memory representation is
aggregated and decoded into a recovery target:
\begin{equation}
\hat{\mathbf r}_t =
H_{\psi}\left(
\left[
\mathbf q_t;
\sum_{i\in\mathcal F_t}
\bar{\alpha}_{ti}\mathbf v_i
\right]\right),
\end{equation}
where $\hat{\mathbf r}_t=
(\hat{\mathbf p}_t,\hat{\mathbf R}_t,\hat g_t)$
specifies the target position, orientation,
and gripper configuration.
If no compatible reference is found,
the system invokes fallback recovery.

To train FCRT without failure data, we
construct perturbed execution states from
successful trajectories and use their
corresponding valid states $\mathbf r_t^+$
as recovery targets.
The perturbed states are processed by JCFD
to obtain factor-wise evidence for conditioning.
The training objective is
\begin{equation}
\begin{aligned}
\mathcal L_{\mathrm{FCRT}} ={}&
\lambda_p\|\hat{\mathbf p}_t-\mathbf p_t^+\|_1\\
&+\lambda_R d_{SO(3)}
(\hat{\mathbf R}_t,\mathbf R_t^+)\\
&+\lambda_g\mathcal L_g(\hat g_t,g_t^+),
\end{aligned}
\end{equation}
where $d_{SO(3)}$ measures geodesic orientation
error and $\mathcal L_g$ denotes the gripper-state
prediction loss. This objective encourages
factor-conditioned prediction of recovery
targets grounded in compatible successful
execution experience.

\noindent\textbf{Constraint-Aware Recovery Execution.}

Since the predicted target does not necessarily
guarantee feasible execution, we refine it under
physical and task-consistency constraints:
\begin{equation}
\begin{aligned}
\mathbf r_t^* =
\arg\min_{\mathbf r\in\mathcal C_t}\quad&
d_{\mathrm{target}}(\mathbf r,\hat{\mathbf r}_t)\\
&+\lambda_{\mathrm{keep}}
\sum_{k\notin\mathcal A_t}
d_k(\mathbf r^k,\mathbf x_t^k)^2,
\end{aligned}
\end{equation}
where $\mathcal C_t$ specifies admissible
configurations, and the second term discourages
unnecessary modifications to reliable physical
factors while allowing kinematic coupling.

A local motion planner generates bounded
corrective actions toward $\mathbf r_t^*$
under kinematic and collision constraints.
The original VLA resumes when the target
tolerances are satisfied and anomaly evidence
remains within calibrated boundaries over
a short stability window. If recovery is
infeasible or anomalies persist, the system
invokes rollback or VLA replanning.

\section{Experiment}
\label{sec:experiment}

We organize our experiments to answer the following questions:
\begin{itemize}
    \item \textbf{End-to-End Performance:} Can our framework improve task success and execution efficiency under both nominal and perturbed conditions compared with existing recovery methods? (see Section 4.2)
    \item \textbf{Anomaly Detection:} Does success-only joint consistency learning enable more accurate and timely runtime anomaly detection? (see Section 4.3)
    \item \textbf{Factor Diagnosis and Recovery:} Can calibrated factor-wise evidence reliably identify physical deviations and improve recovery target selection? (see Section 4.4)
    \item  \textbf{Real-World Evaluation:} Can the proposed framework support reliable long-horizon manipulation on real robots under execution disturbances? (see Section 4.5)
\end{itemize}



\begin{table*}[t]
\centering
\caption{End-to-end task performance on LIBERO-10.
We report task-wise success rates, average success
rates, and average execution time.}
\label{table_e2e}
\small
\begin{tabular*}{\textwidth}{@{\extracolsep{\fill}}lcccc@{}}
\toprule

\multirow{2}{*}{LIBERO-10 Task Number}
& \multicolumn{4}{c}{Success Rate (\%) $\uparrow$} \\
\cmidrule(lr){2-5}

& $\pi_0$ \cite{black2024pi_0}
& RC-NF \cite{zhou2026rc}
& Rewind-IL \cite{zheng2026rewindilonlinefailuredetection}
& $\pi_0$ + SAVER (Ours) \\

\midrule

T0 & 94.34 & 93.33 & 91.70 & \textbf{96.67} \\
T1 & 92.59 & 91.67 & 96.70 & \textbf{100.00} \\
T2 & 83.33 & 78.33 & 75.00 & \textbf{91.67} \\
T3 & 90.91 & 96.67 & \textbf{98.33} & \textbf{98.33} \\
T4 & 90.91 & 78.33 & 86.67 & \textbf{91.67} \\
T5 & 92.72 & 90.00 & \textbf{97.50} & 94.88 \\
T6 & 83.33 & 88.33 & 88.33 & \textbf{91.67} \\
T7 & 92.59 & 91.67 & 91.67 & \textbf{96.67} \\
T8 & 55.80 & 64.17 & 67.50 & \textbf{69.18} \\
T9 & 78.13 & 63.33 & 73.33 & \textbf{91.67} \\

\midrule

Avg. SR (\%) $\uparrow$
& 85.46 & 83.58 & 86.67 & \textbf{92.24} \\

Avg. Time (s) $\downarrow$
& \textbf{30.26} & 36.32 & 34.28 & \textbf{33.44} \\

\bottomrule
\end{tabular*}
\end{table*}

\subsection{Experimental Setup}

\noindent\textbf{Benchmarks.}
We evaluate our framework on two robotic manipulation benchmarks: LIBERO-10 \cite{liu2023libero} and SimplerEnv \cite{li24simpler}. LIBERO-10 consists of ten long-horizon manipulation tasks involving multiple temporally dependent interactions, providing a challenging setting for evaluating accumulated execution errors and autonomous recovery. SimplerEnv provides real-to-simulation manipulation environments based on real robotic platforms, including Google Robot and WidowX. We select eight tasks to evaluate the generality of our framework across diverse manipulation scenarios and robotic embodiments.

\noindent\textbf{Data Collection and Evaluation Protocol.}
For each benchmark, we collect 1,600 closed-loop execution trajectories, divided into 500 successful trajectories for training, 500 for calibration, and 600 held-out trajectories for evaluation (300 successful and 300 failed). Our method and success-only baselines (Fail-Detect, RND and RC-NF) use the successful training split, while supervised STAC and SAFE additionally requires labeled failure data for training. Our method uses successful trajectories for representation learning, distribution modeling, and recovery memory construction.

The calibration set is used for threshold estimation, while the held-out set is reserved for evaluation. For end-to-end evaluation, we conduct separate online rollouts under nominal and perturbed conditions, injecting trajectory, orientation, and gripper disturbances at different stages and magnitudes. All methods are evaluated under matched initial conditions and perturbation settings.


\noindent\textbf{Baselines.}
For end-to-end recovery, we compare our framework with the original VLA policy, RC-NF \cite{zhou2026rc}, and Rewind-IL \cite{zheng2026rewindilonlinefailuredetection}. For anomaly detection, we additionally compare against Fail-Detect \cite{xu2025can}, SAFE \cite{gu2026safe}, RND-based confidence estimation \cite{he2024rediffuser}, and STAC-Single \cite{agia2024unpacking}. While STAC and SAFE uses labeled successful and failed executions. For recovery, we compare our framework with factor-agnostic recovery under external intervention.

\noindent\textbf{Evaluation Metrics.}
We evaluate end-to-end performance using final task success rate and average completion time. For anomaly detection, we report ROC-AUC and balanced accuracy (Bal-Acc). Following prior failure detection evaluations \cite{gu2026safe}, Bal-Acc is defined as $(\mathrm{TPR}+\mathrm{TNR})/2$, where TPR and TNR denote the true positive rate and true negative rate, respectively. Factor-level diagnosis is evaluated using attribution accuracy, macro-F1, and confusion matrices under controlled perturbations. To assess recovery target selection, we further measure recovery success under different retrieval configurations.

\begin{table*}[t]
\caption{Anomaly detection performance on simulation
benchmarks in terms of ROC-AUC and balanced accuracy.}
\label{tab:ROC-AUC}
\centering
\small
\begin{tabular*}{\textwidth}{@{\extracolsep{\fill}}lccccc@{}}
\toprule
\multirow{2}{*}{Method}
& \multirow{2}{*}{Failure Labels}
& \multicolumn{2}{c}{ROC-AUC (\%) $\uparrow$}
& \multicolumn{2}{c}{Bal-Acc. (\%) $\uparrow$} \\
\cmidrule(lr){3-4}
\cmidrule(lr){5-6}
& & LIBERO-10 & SimplerEnv & LIBERO-10 & SimplerEnv \\
\midrule

RND\cite{he2024rediffuser}
\textcolor{gray}{\textit{(ICML'24)}}
& No & 70.85 & 83.24 & 69.35 & 73.40\\

Fail-Detect\cite{xu2025can}
\textcolor{gray}{\textit{(RSS'25)}}
& No & 77.48 & 87.54 & 78.80 & 68.72\\

RC-NF\cite{zhou2026rc}
\textcolor{gray}{\textit{(CVPR'26)}}
& No & 80.20 & 88.74 & 82.42 & 80.70 \\

STAC-Single\cite{agia2024unpacking}
\textcolor{gray}{\textit{(CoRL'24)}}
& Yes & 67.72 & 69.21 & 76.40 & 72.48\\

SAFE-LSTM\cite{gu2026safe}
\textcolor{gray}{\textit{(NIPS'25)}}
& Yes & 77.82 & 89.10 & 79.35 & 81.36 \\

\textbf{JCFD (Ours)}
& No & \textbf{92.70} & \textbf{90.57}
& \textbf{89.20} & \textbf{82.62} \\

\bottomrule
\end{tabular*}
\end{table*}




\subsection{End-to-End Performance}

\noindent\textbf{Task success.}
The primary objective of SAVER is to improve end-to-end execution reliability by integrating anomaly monitoring, physical deviation diagnosis, and local recovery into a unified framework. As shown in Table~\ref{table_e2e}, $\pi_0$ + SAVER achieves a task success rate of 92.24\%, outperforming the original $\pi_0$
by 6.78 percentage points. This improvement indicates that runtime monitoring and recovery can enhance long-horizon task
completion without additional policy training. Rather than relying solely on the policy's ability to correct execution deviations, SAVER explicitly identifies abnormal execution states and performs targeted corrections before resuming the original policy.

\noindent\textbf{Execution efficiency.}
Beyond task success, we evaluate the execution efficiency of SAVER. As shown in Table~\ref{table_e2e}, SAVER achieves an average execution time of 33.44s, outperforming RC-NF (36.32s) and Rewind-IL (34.28s), while introducing only a modest overhead compared with the original $\pi_0$ policy (30.26s). Notably, SAVER improves the average task success rate from 85.46\% to 92.24\%, with only 3.18s of additional execution time. These results demonstrate that factor-guided local recovery improves execution reliability while maintaining competitive efficiency by avoiding unnecessary repetition of completed task segments.




\begin{figure*}[t]
  \centering
  \includegraphics[width=\linewidth]{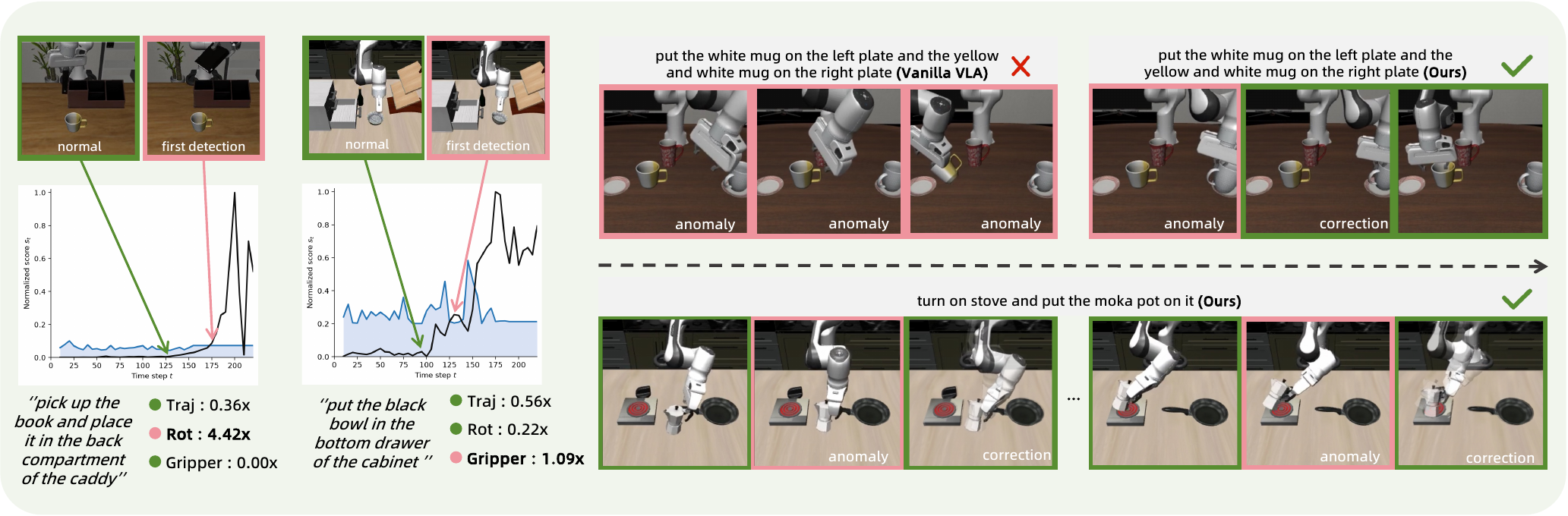}
  \caption{Qualitative visualization of anomaly detection, factor-level diagnosis, and self-healing recovery during $\pi_0$ execution. The left panel illustrates orientation and gripper anomalies through representative execution states, temporal joint and factor-wise anomaly scores, and score-to-threshold ratios.The right panel compares failed vanilla VLA execution with successful factor-guided recovery (top), and demonstrates repeated anomaly detection, local correction, and policy resumption during a long-horizon task (bottom).}
  \label{fig:vis}
\end{figure*}

\subsection{Anomaly Detection Performance}

Table~\ref{tab:ROC-AUC} compares anomaly detection performance on LIBERO-10 and SimplerEnv. On LIBERO-10, JCFD achieves a ROC-AUC of \textbf{92.70\%} and a balanced accuracy of \textbf{89.20\%}, outperforming the strongest baseline, RC-NF, by 12.50 and 6.78 percentage points, respectively. On SimplerEnv, JCFD achieves the best ROC-AUC of \textbf{90.57\%} and balanced accuracy of \textbf{82.62\%}, exceeding SAFE-LSTM by 1.47 and 1.26 percentage points, respectively. Notably, JCFD requires no labeled failure trajectories and consistently outperforms both success-only methods, such as RC-NF and Fail-Detect, and supervised detectors, including SAFE-LSTM.

The improvement is particularly pronounced on LIBERO-10, while the smaller margin on SimplerEnv may reflect greater variability among successful executions, making normal and abnormal behaviors more difficult to distinguish. Nevertheless, the consistent improvements across both benchmarks demonstrate the effectiveness of the proposed joint consistency modeling under different manipulation settings. Rather than learning from observed failure patterns, our method constructs pseudo-inconsistent samples from successful demonstrations, encouraging the encoder to capture cross-modal execution consistency and identify deviations from normal execution.

Figure~\ref{fig:vis} further provides qualitative examples of anomaly detection and factor-level diagnosis during failed $\pi_0$ executions. The temporal evolution of joint and factor-wise anomaly scores illustrates how the proposed framework detects execution deviations while identifying the corresponding physical anomaly factors, providing diagnostic evidence for subsequent recovery.


\begin{table}[t]
\centering
\caption{Factor-level diagnosis performance under controlled anomaly injections. }
\label{tab:factor_diagnosis}
\small
\setlength{\tabcolsep}{5pt}
\begin{tabular}{lccc}
\toprule
Method 
& Top-1 Acc. 
& Macro-F1 
& Delay  \\
\midrule
JCFD (Ours)
& 84.13\%
& 82.25\%
& 0.84s \\
\bottomrule
\end{tabular}
\end{table}


\begin{table}[t]
\centering
\caption{Ablation of pseudo-inconsistency learning and temporal regularization on LIBERO-10.}
\label{tab:ablation}
\small
\begin{tabular}{lcccc}
\toprule
Variant & Pseudo. & Temp. & Bal-Acc. $\uparrow$\\
\midrule
Joint encoder(recon.) &  &  & 77.30\\
+ Pseudo-inconsistency & \checkmark &  & 86.02\\
+ Temporal regularization &  & \checkmark  & 85.48\\
Full & \checkmark & \checkmark &  \textbf{89.20}\\
\bottomrule
\end{tabular}
\end{table}


\subsection{Diagnosis and Recovery Analysis}

\begin{figure}[t]
  \centering
  \includegraphics[width=\linewidth]{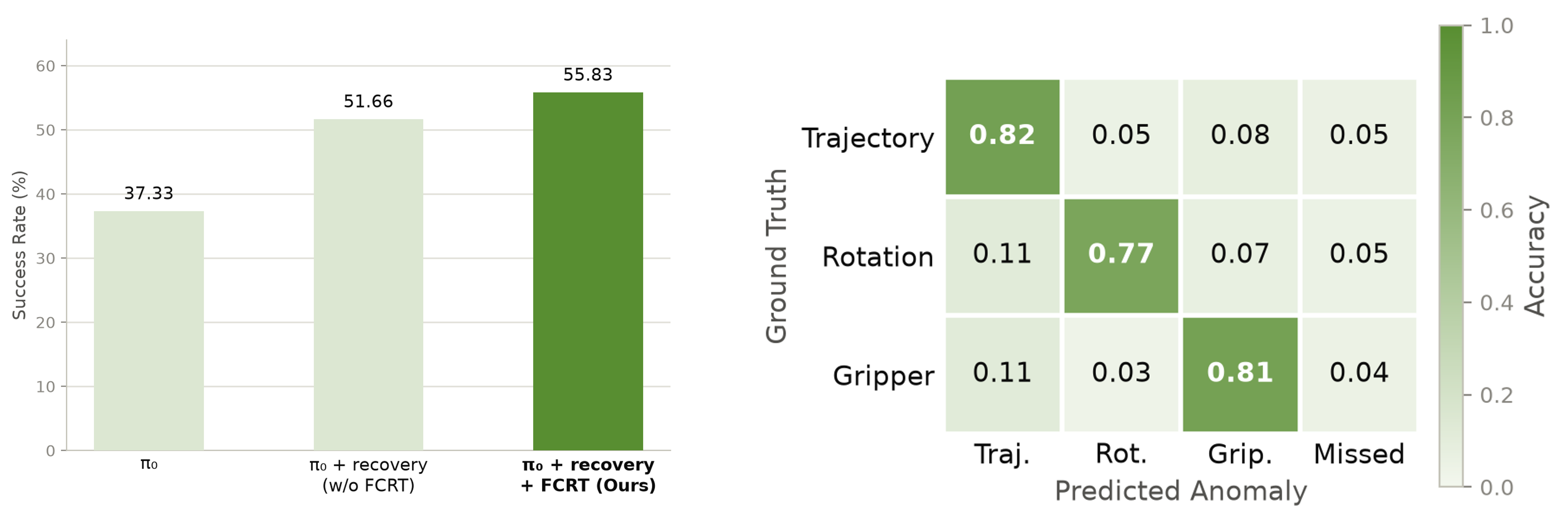}
  \caption{Factor-level diagnosis and recovery performance on LIBERO-10 under controlled injected anomalies. 
  Left: Final task success rates of different recovery strategies. Right: Confusion matrix of trajectory, rotation, and gripper anomaly attribution, including missed detections.
}
  \label{fig:confuse}
\end{figure}

\noindent\textbf{Factor-level diagnosis.}
Unlike conventional failure detectors that provide
only an overall anomaly score, JCFD further identifies
physical deviation factors. As shown in
Table~\ref{tab:factor_diagnosis}, JCFD achieves
84.13\% Top-1 attribution accuracy and 82.25\%
Macro-F1, with an average detection delay of
0.84\,s. In Figure~\ref{fig:confuse} The confusion matrix reveals that
rotation and gripper anomalies are occasionally
misattributed to trajectory deviations, suggesting
potential cross-factor coupling.

We further investigate the contributions of
pseudo-inconsistency learning and temporal
regularization in Table~\ref{tab:ablation}.
Compared with the reconstruction-based encoder
(77.30\% Bal-Acc), the two components individually
improve Bal-Acc to 86.02\% and 85.48\%,
respectively, while their combination achieves
89.20\%. These results highlight the complementary
benefits of cross-modal inconsistency learning and
temporal regularization for robust anomaly detection,
while factor-wise evidence provides actionable
diagnostic information for subsequent recovery.


\noindent\textbf{Factor-guided recovery.}
We further investigate whether factor-wise diagnostic evidence benefits downstream recovery. Compared with the original $\pi_0$ policy, the final success rate improves by 18.50 percentage points. Compared with fixed recovery, FCRT improves the final task success rate from 51.66\% to 55.83\%. By incorporating factor-wise evidence into recovery target selection, FCRT enables more targeted corrections, contributing to improved task completion.



\begin{figure}[t]
  \centering
  \includegraphics[width=\linewidth]{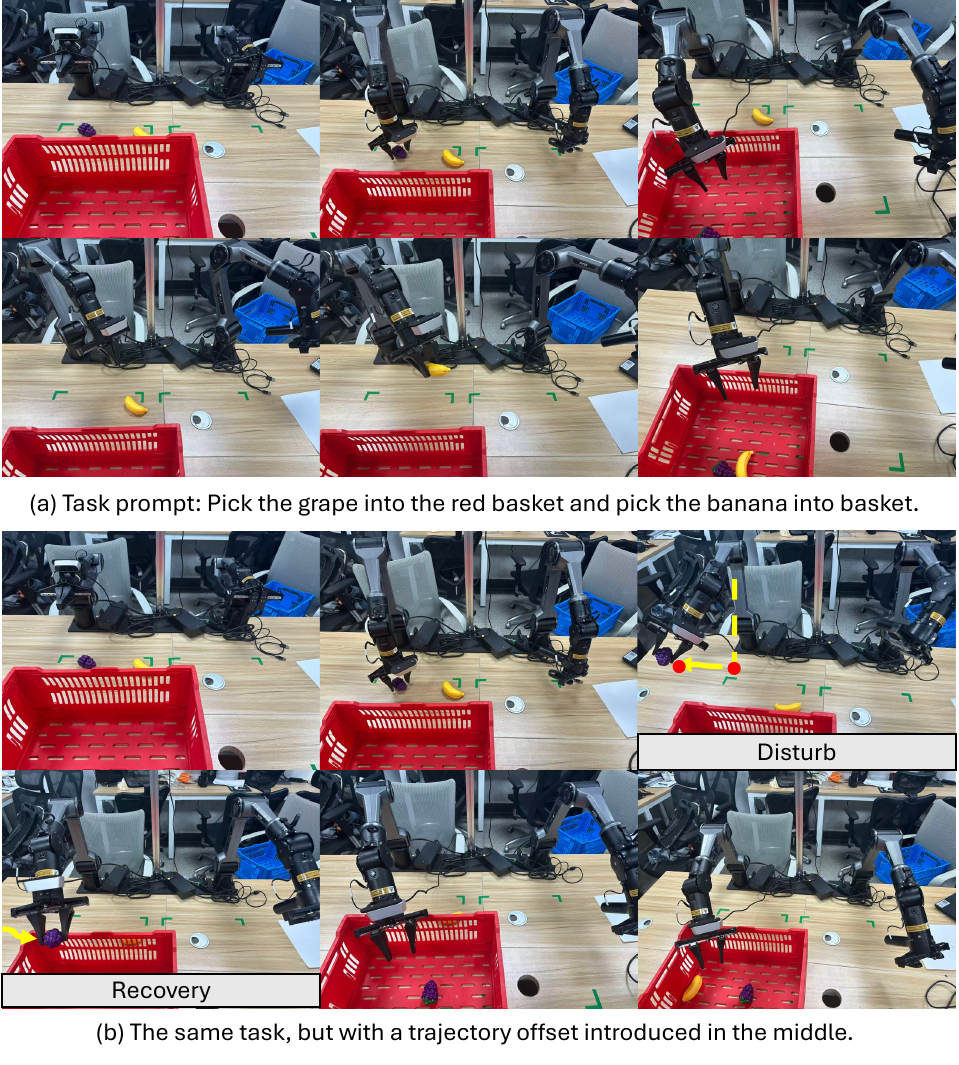}
  \caption{Real-world experimental setup and execution trajectories.}
  \label{fig:real_word}
\end{figure}


\begin{figure}[t]
  \centering
  \includegraphics[width=\linewidth]{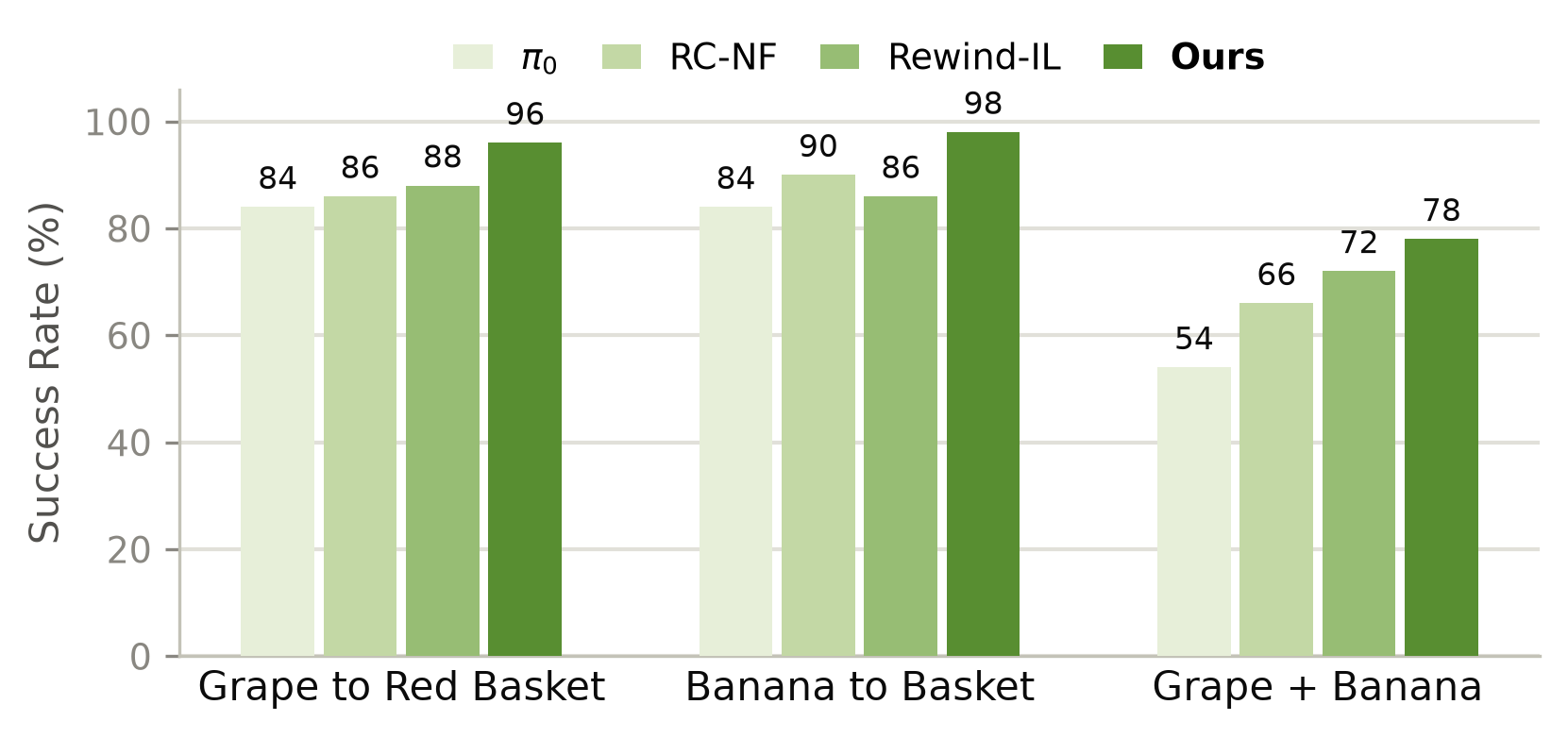}
  \caption{Real-world evaluation on AgileX PIPER Robots.}
  \label{fig:real_result}
\end{figure}



\subsection{Real-World Evaluation}

We conduct real-world experiments using an AgileX PiPER robotic arm equipped with a parallel gripper and an Orbbec DaBai RGB-D camera. We evaluate three manipulation tasks: (1) placing a grape into a red basket, (2) placing a banana into a basket, and (3) sequentially completing both operations, as illustrated in Fig.~\ref{fig:real_word}. For each task, we collect 100 successful demonstrations for detector training and recovery reference construction, and conduct 50 evaluation trials. During evaluation, controlled end-effector perturbations are injected during grasping to induce execution deviations. Upon anomaly detection, our framework autonomously performs local recovery and resumes task execution. As shown in Fig.~\ref{fig:real_result}, our method improves recovery and final task success rates compared with baseline strategies.

\section{Conclusion}

In this paper, we present SAVER, a runtime diagnosis-to-recovery framework for reliable VLA manipulation. Leveraging successful execution experience, our framework learns joint execution consistency through pseudo-inconsistency discrimination, identifies physical deviations via calibrated factor-wise evidence, and performs targeted local recovery while preserving valid task progress. Extensive experiments demonstrate improved anomaly detection and task success without retraining the underlying VLA policy. Beyond the proposed recovery strategy, SAVER provides a modular foundation for integrating more advanced recovery mechanisms.

\noindent\textbf{Discussion.}
Our method primarily addresses locally recoverable physical deviations. More complex failures may require higher-level replanning or additional corrective demonstrations through approaches such as DAgger, which we leave for future work.
{\small
\bibliographystyle{ieeenat_fullname}
\bibliography{main}
}
\end{document}